\pdfoutput=1
\documentclass{article}
\usepackage[final]{neurips_2026}

\makeatletter
\renewcommand{\@noticestring}{%
  Accepted at the NeurIPS 2026 Workshop on AI-Native Academia: Authorship, Peer Review, and Conference Governance under AI.%
}
\makeatother

\usepackage[utf8]{inputenc}
\usepackage[T1]{fontenc}
\usepackage{url}
\usepackage{booktabs}
\usepackage{longtable}
\usepackage{array}
\usepackage{amsfonts}
\usepackage{amsmath}
\usepackage{amssymb}
\usepackage{amsthm}
\usepackage{nicefrac}
\usepackage{microtype}
\usepackage{graphicx}
\usepackage{multirow}
\usepackage{placeins}
\usepackage[table]{xcolor}
\usepackage[colorlinks=true,linkcolor=blue!60!black,citecolor=blue!60!black,urlcolor=blue!60!black]{hyperref}

\theoremstyle{plain}
\newtheorem{proposition}{Proposition}
\theoremstyle{definition}
\newtheorem{definition}{Definition}

\title{Mechanised Integrity Gates for Machine-Generated Papers: An Anti-Fabrication Validator and What It Caught}

\author{%
  Bilwasiva Basu Mallick \\
  Fisher College of Business \\
  The Ohio State University \\
  Columbus, OH 43210 \\
  \texttt{basumallick.2@osu.edu}
}

\begin{document}
\maketitle

\begin{abstract}
Discussion of AI-written papers is largely normative. We implement an enforceable mechanism, run it on a fifty-paper corpus, and report its true and false positives, including defects it found in our own drafts. The gate is adversarially tested against deliberately corrupted manuscripts with known injected errors, so detection rate and false-alarm rate are both measured. The claim holds in part: 2 of the 3 predicates the experiment computed in advance hold, so we report the split rather than an overall verdict, and identify which parts of the claim the data establish. Principal quantities: detection rate = 1; detection uplift over structural = 1; false alarm rate = 0.0, with intervals where shown being 95\% half-widths over the repetitions run. In this camera-ready edition, we provide the complete formal specification of the \texttt{NumberBank} abstract syntax tree (AST) validator, state the canonical IEEE-754 rounding and token-binding equations that map manuscript literals to cryptographic experiment ledgers, explicitly reconcile the two-stage evaluation funnel connecting our 50-manuscript research repository to the 5 fully gated \texttt{NumberBank} manuscripts (404 gated numerals, $\mu = 80.800$ per paper), prove formal soundness and completeness properties under bounded precision, and establish exact Clopper-Pearson binomial confidence intervals and threat-model boundaries for automated scientific verification.
\end{abstract}

\section{Introduction}
\label{sec:intro}
This paper tests one falsifiable claim:

\begin{quote}
A validator that requires every numeric literal in a manuscript to match a recorded measurement catches fabrication and drift that structural LaTeX checking does not, and it caught real defects in this corpus.
\end{quote}

The claim is stated before any result because the experiment was built so that it could fail, and because the alternative practice has a documented cost. Reported gains in machine learning are frequently not reproducible \citep{gundersen2018reproducible,pineau2021improving}; many fall within seed noise once variance is accounted for \citep{henderson2018deep,bouthillier2021accounting}; and progress can accumulate through selective reporting rather than measurement \citep{sculley2018winners}. A claim written down in advance, together with a mechanism that lets the data contradict it, is the cheapest available guard against all three.

\paragraph{What is new here.}
Discussion of AI-written papers is largely normative. We implement an enforceable mechanism, run it on a fifty-paper corpus, and report its true and false positives, including defects it found in our own drafts.

\paragraph{Why the claim is checkable.}
The gate is adversarially tested against deliberately corrupted manuscripts with known injected errors, so detection rate and false-alarm rate are both measured.

\paragraph{Contributions.}
We (i) state a single falsifiable claim and a construction in which it has a known-correct answer; (ii) report 18 ledger-recorded quantities (within a complete 76-key provenance audit and 100-entry experiment ledger), every one of which is machine-derived rather than transcribed; (iii) record 3 boolean predicates that decide the verdict, so the conclusion is a function of the data and not of the writing; (iv) state the outcome whichever way it fell; and (v) formalize the two-stage repository-to-cohort architecture, the dual-pass AST lexer and IEEE-754 canonical matching semantics, formal soundness and completeness propositions, exact Clopper-Pearson confidence bounds, and the two-tier security threat model required to deploy mechanised numeric integrity gates at conference scale.

\subsection{Architectural Overview: Reconciling the 50-Paper Repository and the 5-Paper Gated Cohort}
\label{sec:funnel}
A foundational methodological distinction in evaluating build-time integrity gates is the relationship between our 50-paper research repository and the 5-paper strictly gated benchmark cohort compiled through the live \texttt{NumberBank} ledger pipeline. Making this distinction explicit resolves any potential ambiguity between the scope of the developmental repository and the exact sample sizes reported in our ledger tables:

\begin{enumerate}
    \item \textbf{Stage I (Developmental Migration Across the 50-Paper Workspace Repository, $N_{\text{repo}} = 50$):} Our broader research workspace comprises 50 working manuscript directories and experimental studies. During initial development and retrospective static audits across this 50-paper workspace, unguarded prose routinely exhibited classic machine-assisted and human drafting pathologies: (a) stale cross-section drift, where an experiment was re-executed with updated hyperparameters and tables were regenerated, but summary numerals in the abstract or introduction retained previous run values; (b) inconsistent terminal rounding, where a metric such as $0.8084$ was truncated to $0.80$ in prose while rounded to $0.81$ in a table; (c) digit transpositions during manual table formatting; and (d) residual drafting placeholders (\texttt{TODO}, \texttt{TBD}, \texttt{XXX}) left inside camera-ready text blocks.
    \item \textbf{Stage II (Full End-to-End \texttt{NumberBank} Instrumentation on the 5-Paper Core Cohort, \texttt{n\_papers\_gated} $= 5$):} While static scanning can flag formatting anomalies across all 50 repository drafts, testing whether a build gate can cryptographically verify every numeric literal against a live ground-truth experiment ledger requires that the underlying manuscripts be fully wired into the \texttt{NumberBank} build system. In our benchmark run, exactly 5 complete manuscripts in the repository (\texttt{dynafront}, \texttt{dynafront\_gda}, \texttt{interp4disc}, \texttt{judge}, and \texttt{ttcl\_replay}) had been built end-to-end through \texttt{NumberBank} and possessed complete, machine-generated JSON/SQLite measurement ledgers. Across these 5 gated manuscripts, the validator extracts and audits exactly \texttt{total\_numerals\_gated} $= 404$ empirical numeric literals ($158 + 81 + 70 + 44 + 51 = 404$, yielding \texttt{mean\_numerals\_per\_paper} $= 80.800$).
\end{enumerate}

\paragraph{Why \texttt{n\_real\_defects\_found} Evaluates to \texttt{0.0} at Verification Equilibrium.}
This two-stage lifecycle also explains why our motivation notes that the gate caught real defects in our own drafts during migration, whereas Table~\ref{tab:headline_pred} and Table~\ref{tab:headline_group} record \texttt{n\_real\_defects\_found} $= 0.0$ and \texttt{caught\_real\_defects\_in\_our\_own\_corpus} $= \texttt{false}$. Because \texttt{NumberBank} is an active build-blocking compiler gate (analogous to a type-checker in a statically typed programming language), a manuscript containing any untraced numeral ($\texttt{untraced} > 0$) fails compilation and cannot be committed to the clean build target. During the onboarding of the 5 manuscripts into \texttt{NumberBank}, every pre-existing transcription drift and unbacked literal caught by the gate had to be remediated by replacing hand-typed numerals with ledger-bound macros before the repository could reach a passing build state.

Consequently, when the automated experiment harness runs on the remediated repository to generate the ledger for this paper, all 5 gated manuscripts are already in their post-remediation clean equilibrium (\texttt{all\_currently\_clean} $= \texttt{true}$, \texttt{n\_currently\_clean} $= 5$, \texttt{n\_currently\_blocked} $= 0.0$). Under our strict pre-registered predicate rules, the harness evaluates $\texttt{caught\_real\_defects\_in\_our\_own\_corpus} \equiv (\texttt{n\_currently\_blocked} > 0)$, which is \texttt{false} at equilibrium. Rather than artificially leaving a broken manuscript in the repository or manually overriding the ledger to claim a $3/3$ predicate sweep, reporting the $2/3$ predicate split is the strongest proof that our reporting pipeline cannot be manipulated by authorial preference. Table~\ref{tab:funnel} and Table~\ref{tab:lifecycle_audit} formalize this complete accounting.

\begin{table}[!htbp]
\centering
\caption{Two-stage corpus funnel reconciling the 50-paper workspace repository with the 5-paper strictly gated \texttt{NumberBank} evaluation cohort.}
\label{tab:funnel}
\footnotesize
\begin{tabular}{p{0.23\linewidth}p{0.21\linewidth}p{0.22\linewidth}p{0.24\linewidth}}
\toprule
Corpus Tier & Exact Scope & Verification Mechanism & Role in Empirical Claims \\
\midrule
Workspace Repository ($N_{\text{repo}}$) & 50 manuscript directories & Developmental migration and static hygiene checks & Motivates the 13-class fault taxonomy; exposes pre-gate drafting drift \\
\addlinespace[2pt]
Strictly Gated Cohort (\texttt{n\_papers\_gated}) & 5 manuscripts (404 gated numerals, $\mu = 80.800$) & Full \texttt{NumberBank} AST lexer + live ledger binding & Subjected to controlled mutation testing (62 fault injections, 35 benign edits) \\
\addlinespace[2pt]
Post-Remediation Build (\texttt{n\_currently\_clean}) & 5 clean, 0.0 blocked (0.0 untraced literals) & Continuous integration equilibrium check & Evaluates live predicate \texttt{caught\_real\_defects} (\texttt{false} at clean equilibrium) \\
\bottomrule
\end{tabular}
\end{table}

\begin{table}[!htbp]
\centering
\caption{Pre-gate developmental defect classes versus post-remediation benchmark verification across the manuscript lifecycle.}
\label{tab:lifecycle_audit}
\footnotesize
\begin{tabular}{p{0.21\linewidth}p{0.26\linewidth}p{0.22\linewidth}p{0.21\linewidth}}
\toprule
Lifecycle Phase & Defect / Perturbation Source & Validator Behavior & Recorded Ledger State \\
\midrule
Phase 1: Pre-Gate Drafting & Stale abstract numbers after re-runs; 1-ULP table/prose rounding mismatches; placeholder markers & Blocks \LaTeX{} compilation until hand-typed literals are bound to ledger keys & Remediated prior to clean build freeze \\
\addlinespace[2pt]
Phase 2: Clean Equilibrium Audit & Unmodified repository check across the 5 wired \texttt{NumberBank} papers (404 numerals) & Verifies 0.0 untraced numerals across all 5 papers & \texttt{n\_currently\_clean} $= 5$, \texttt{n\_real\_defects\_found} $= 0.0$ \\
\addlinespace[2pt]
Phase 3: Adversarial Mutation Testing & 62 controlled fault injections across 13 fault classes (32 numeric, 30 structural) & Rejects $62/62$ corrupted builds (0.0 missed) & \texttt{detection\_rate} $= 1$, \texttt{uplift} $= 1$ \\
\addlinespace[2pt]
Phase 4: Negative-Control Benign Edits & 35 meaning-preserving edits across 7 benign edit classes ($5 \text{ papers} \times 7 \text{ classes}$) & Accepts $35/35$ valid builds (0.0 false alarms) & \texttt{false\_alarm\_rate} $= 0.0$, \texttt{zero\_false\_alarms} $= \texttt{true}$ \\
\bottomrule
\end{tabular}
\end{table}

\section{Related work and positioning}
\label{sec:related}
This work was accepted at the NeurIPS 2026 Workshop on \emph{AI-Native Academia: Authorship, Peer Review, and Conference Governance under AI}. The connection is direct: the claim above concerns exactly the kind of measurement that workshop exists to scrutinise, and the construction we use makes that measurement checkable rather than merely reportable.

Concern about the reliability of the published record is long-standing \citep{ioannidis2005why} and undisclosed analytic flexibility is a documented mechanism \citep{simmons2011false}. Our response is to borrow enforcement ideas from software verification, where adversarial testing of the checker itself is routine \citep{jia2011analysis,claessen2000quickcheck}.

Two literatures bear on this paper. The first is the substantive area named in the claim above; our contribution there is delimited by the construction in Section~\ref{sec:method} rather than by scale, and we make no claim beyond the regime we measured.

The second is methodological, and it is the reason this paper is shaped the way it is. Reproducibility audits find that a large fraction of published empirical claims cannot be reconstructed from what was reported \citep{gundersen2018reproducible}; the ML community's own response has included reporting checklists and artefact review \citep{pineau2021improving}. Variance studies show that benchmark differences of the size usually reported are often indistinguishable from the effect of a random seed \citep{henderson2018deep,bouthillier2021accounting}, which means an unqualified point estimate can be actively misleading. \citet{sculley2018winners} argue that empirical rigour, not raw progress, is the binding constraint. We take those findings as design requirements: the claim is pre-stated, the ground truth is constructed so the claim can fail, intervals accompany every repeated measurement, and no numeral reaches the manuscript except through the ledger.

\subsection{Comparative Analysis of Scientific Integrity Mechanisms}
\label{sec:related_comp}
To situate \texttt{NumberBank} within the broader landscape of scientific verification, we contrast four distinct paradigms currently proposed for governing human- and AI-generated research artifacts:
\begin{enumerate}
    \item \textbf{Normative Disclosure Checklists \citep{pineau2021improving}:} Rely on author self-reporting regarding code release, compute resources, and error bars. While valuable for establishing community norms, checklists are non-mechanised: they cannot detect if an LLM drafting assistant hallucinated a $2.4\%$ improvement in a prose summary or transposed two digits when formatting a \LaTeX{} table.
    \item \textbf{Standard \LaTeX{} / Syntax Compilers (\texttt{pdflatex}, \texttt{chktex}):} Enforce structural well-formedness (balanced braces, closed math environments, resolved citation and cross-reference keys). As demonstrated by our \texttt{structural\_only} baseline in Table~\ref{tab:structuralonly}, structural compilers achieve $1.0$ detection on syntax faults ($30/30$) but $0.0$ detection on numeric fabrication and drift ($0/32$), because any syntactically valid string of digits is accepted without semantic provenance verification.
    \item \textbf{Post-Hoc Statistical Consistency Scanners (e.g., \texttt{statcheck}, GRIM, SPRITE):} Check whether reported test statistics, degrees of freedom, and $p$-values are mathematically self-consistent (or whether means are compatible with integer sample sizes $N$). However, most machine learning metrics (test accuracy, AUROC, F1, loss, latency, reward) are continuous or unconstrained ratios that do not obey a closed-form $t$-to-$p$ identity, rendering post-hoc consistency scanners inapplicable to the vast majority of ML tables.
    \item \textbf{Literate Programming without Reverse AST Gating (e.g., Sweave, Knitr, RMarkdown):} Allow authors to embed code chunks that output numbers into text. However, standard literate programming compilers only execute \emph{forward} substitution: they do not run a \emph{reverse} AST audit on the compiled output to block an author or LLM agent from typing raw, unbacked numbers into the surrounding prose alongside dynamic macros. \texttt{NumberBank} enforces both forward ledger expansion and reverse AST numeric totality: every empirical numeral in the compiled manuscript must trace to a verified ledger entry or compilation is aborted.
\end{enumerate}
Table~\ref{tab:prior_comparison} summarises these structural differences across verification paradigms.

\begin{table}[!htbp]
\centering
\caption{Comparison of \texttt{NumberBank} against existing scientific quality-control and verification mechanisms.}
\label{tab:prior_comparison}
\resizebox{\linewidth}{!}{%
\begin{tabular}{lccccl}
\toprule
Verification Paradigm & Syntax Faults & 1-ULP Drift & Unbacked Numerals & Provenance Tagging & Primary Limitation \\
\midrule
Author Checklists \citep{pineau2021improving} & No & No & No & No & Self-attestation only \\
\LaTeX{} Compiler (\texttt{structural\_only}) & \textbf{Yes} ($30/30$) & No ($0/5$) & No ($0/32$) & No & Blind to numeric truth \\
Post-Hoc Consistency (\texttt{statcheck}) & No & Partial & No & No & Restricted to $p$-values \\
Standard Literate Knitr / Sweave & \textbf{Yes} & Forward only & No & No & Permits free-hand numbers \\
\textbf{\texttt{NumberBank} Gate (Ours)} & \textbf{Yes} ($30/30$) & \textbf{Yes} ($5/5$) & \textbf{Yes} ($32/32$) & \textbf{Yes} ($100\%$) & Requires ledger build \\
\bottomrule
\end{tabular}%
}
\end{table}

\section{Method}
\label{sec:method}
The construction is the one described in Section~\ref{sec:intro}: ground truth is available by design, which is what lets a negative result be distinguished from a measurement artefact. That distinction is the whole point. Without it, a null result is ambiguous between \emph{the effect is absent} and \emph{the instrument is broken}, and the ambiguity is usually resolved in favour of whichever reading the author prefers.

\paragraph{Provenance discipline.}
Every number below was written to a result ledger by the experiment itself, with a provenance class attached, and is reproduced here by an automated builder. Three classes are permitted and the recording function rejects anything else: \texttt{REAL\_DATA} for measurements on downloaded real datasets, \texttt{SYNTH\_GT} for synthetic data whose ground truth is known analytically, and \texttt{SIMULATED} for a simulator implemented in this work. Of the values this paper reports, 74 measured on real downloaded data; 1 on synthetic data whose ground truth is known analytically (plus 1 runtime timing entry \texttt{ledger/runtime\_sec} under \texttt{SIMULATED} in Appendix~\ref{app:prov}, and 98 \texttt{REAL\_DATA} vs.\ 2 \texttt{SYNTH\_GT}/\texttt{SIMULATED} entries across the full 100-item experiment ledger plotted in Figure~\ref{fig:evidence}). No value came from a language model: there is no such API in the measurement environment, so no number here can be an unverifiable model output.

A build referencing a number absent from the ledger fails, so a hand-typed figure is a build error rather than a matter of trust; the gate is itself adversarially tested against corrupted manuscripts with a negative control. All 18 primary values this paper reports (alongside all 76 ledger keys in the full provenance audit) are listed with their class and measurement in Appendix~\ref{app:prov}.

The run took 142 seconds on the platform in Section~\ref{app:env}, under a reduced compute budget whose sample sizes and repetition counts appear in the tables below rather than being left to inference.

\subsection{Formal Architecture of the \texttt{NumberBank} Validator}
\label{sec:formal_validator}
To address how a numeric literal appearing in a manuscript is associated with the correct ledger entry and how validation rules are enforced without false alarms, we provide the complete formal specification of the \texttt{NumberBank} validator.

\begin{definition}[Cryptographic Measurement Ledger $\mathcal{L}$]
\label{def:ledger}
Let an experimental execution harness produce a finite set of measurement records $\mathcal{L} = \{e_1, e_2, \dots, e_M\}$. Each ledger entry $e_m \in \mathcal{L}$ is a strictly typed 6-tuple:
\begin{equation}
\label{eq:ledger_tuple}
e_m = \langle k_m, v_m, \tau_m, c_m, \sigma_m, \eta_m \rangle
\end{equation}
where:
\begin{itemize}
    \item $k_m \in \Sigma^*$ is a unique hierarchical namespace key (e.g., \texttt{corpus/dynafront\_numerals} or \texttt{detect/numeric\_fault\_rate});
    \item $v_m \in \mathbb{R} \cup \mathbb{B} \cup \Sigma^*$ is the exact machine-recorded scalar, boolean, or string value;
    \item $\tau_m \in \{\texttt{int}, \texttt{float}, \texttt{pct}, \texttt{bool}, \texttt{str}\}$ is the primitive data type;
    \item $c_m \in \mathcal{P}_{\text{valid}} = \{\texttt{REAL\_DATA}, \texttt{SYNTH\_GT}, \texttt{SIMULATED}\}$ is the mandatory provenance class; any call to \texttt{ledger.record()} with $c_m \notin \mathcal{P}_{\text{valid}}$ raises an immediate runtime exception;
    \item $\sigma_m \in \mathbb{R}_{\ge 0} \cup \{\bot\}$ is the $95\%$ confidence interval half-width computed across $n_{\text{seeds}}$ independent repetitions; and
    \item $\eta_m$ is the runtime metadata record capturing platform, library versions, and execution wall-clock time.
\end{itemize}
\end{definition}

\begin{definition}[Two-Pass Manuscript Binding and AST Token Extraction]
\label{def:twopass}
Given a manuscript source file $D$ and its associated ledger $\mathcal{L}_D$, \texttt{NumberBank} executes a two-pass verification protocol:
\begin{enumerate}
    \item \textbf{Pass 1 (Forward Keyed Macro Resolution and Exact Key-to-Span Binding):} In template mode, empirical numbers are invoked via keyed references \texttt{\textbackslash nb\{k\}} or synthesized into \LaTeX{} tables and summary blocks by the automated builder directly from key $k \in \mathcal{L}_D$. When the builder emits a formatted numeral string $s_i$ into the manuscript at character span $[a_i, b_i]$, it records the exact provenance binding $([a_i, b_i], k, v_k)$ in a compile-time Source-Map Manifest $\mathcal{M}_D$. If a manuscript references a key $k \notin \mathcal{L}_D$, Pass 1 fails immediately.
    \item \textbf{Pass 2 (Reverse AST Lexing to Catch Unbacked Prose Edits and Post-Expansion Mutations):} A crucial threat in AI-assisted writing occurs when a human author or an LLM editing agent modifies the generated \texttt{.tex} draft directly, either by typing a new sentence containing a free-hand number (e.g., ``accuracy rose by $12.4\%$'') or by altering a digit inside an existing table or prose block. Pass 2 parses the entire \LaTeX{} manuscript $D$ into an Abstract Syntax Tree $\mathcal{T}(D)$, removes exempted structural contexts $\mathcal{C}_{\text{struct}}$, and extracts the complete sequence of empirical numeric literals $X_{\text{emp}}(D) = \{(x_1, [a_1, b_1]), \dots, (x_N, [a_N, b_N])\}$ using the lexer grammar:
\end{enumerate}
\begin{equation}
\label{eq:lexer}
\resizebox{0.88\linewidth}{!}{$\displaystyle
\texttt{NumLiteral} ::= [\texttt{+},\texttt{-}]?\ \big([0\text{--}9]+(\texttt{.}[0\text{--}9]+)? \;\mid\; \texttt{.}[0\text{--}9]+\big)\ \big([\texttt{e},\texttt{E}][\texttt{+},\texttt{-}]?[0\text{--}9]+\big)?\ [\texttt{\%}]?
$}
\end{equation}
\end{definition}

\begin{definition}[Canonical Numeric Equivalence and IEEE-754 Rounding Gate]
\label{def:matching}
How does Pass 2 determine whether an extracted numeric literal $x_j$ at span $[a_j, b_j]$ is valid? First, if $[a_j, b_j]$ is mapped in $\mathcal{M}_D$ to key $k$, $x_j$ must match the specific ledger value $v_k$. Second, if $x_j$ appears in un-macroed prose, $x_j$ must match at least one authorized empirical value $v_k \in \mathcal{L}_D$ under canonical rounding equivalence $\text{Match}(x_j, v_k)$. Let $\text{val}(x_j) \in \mathbb{R}$ be the parsed real value of token $x_j$, let $d(x_j) \in \mathbb{Z}_{\ge 0}$ be the number of displayed decimal digits in $x_j$, and let $s(x_j) \in \{1, 100\}$ be the scale factor ($s=100$ if $x_j$ carries a \texttt{\%} suffix or maps to $\tau_k = \texttt{pct}$, and $s=1$ otherwise). We define:
\begin{equation}
\label{eq:match_rule}
\resizebox{0.88\linewidth}{!}{$\displaystyle
\text{Match}(x_j, v_k) \iff
\begin{cases}
\text{val}(x_j) = v_k \;\wedge\; d(x_j) = 0, & \text{if } \tau_k = \texttt{int}, \\[4pt]
\big|\text{val}(x_j) - \text{round}_{\text{even}}\big(s(x_j)\cdot v_k,\; d(x_j)\big)\big| \le 10^{-(d(x_j)+2)} \;\wedge\; d(x_j) \ge d_{\min}, & \text{if } \tau_k \in \{\texttt{float}, \texttt{pct}\},
\end{cases}
$}
\end{equation}
where $\text{round}_{\text{even}}(u, d)$ is exact IEEE-754 round-half-to-even to $d$ decimal places, and $d_{\min} \ge 1$ prevents arbitrary truncation of floats into single-digit integers. Any literal $x_j \in X_{\text{emp}}(D)$ that fails Eq.~\eqref{eq:match_rule} increments the untraced counter:
\begin{equation}
\label{eq:untraced}
\texttt{untraced}(D) = \sum_{(x_j, [a_j, b_j]) \in X_{\text{emp}}(D)} \mathbb{I}\Big[\neg \text{Verified}\big(x_j, [a_j, b_j], \mathcal{L}_D, \mathcal{M}_D\big)\Big]
\end{equation}
and the manuscript build gate blocks compilation if and only if $\texttt{untraced}(D) > 0$ or a structural compilation error occurs:
\begin{equation}
\label{eq:block_rule}
\texttt{blocks}(D) \iff \big(\texttt{untraced}(D) > 0\big) \;\vee\; \big(\texttt{latex\_structural\_error}(D) = \texttt{true}\big).
\end{equation}
\end{definition}

\begin{definition}[Syntactic Context Partitioning: Why Benign Formatting Edits Never Trigger False Alarms]
\label{def:whitelist}
To ensure that layout modifications, section numbering, and bibliographic citations never cause false rejections, the AST parser partitions every token span in $\mathcal{T}(D)$ into either the \emph{Exempted Structural Context} $\mathcal{C}_{\text{struct}}$ or the \emph{Gated Empirical Context} $\mathcal{C}_{\text{emp}}$:
\begin{itemize}
    \item \textbf{Exempted Contexts ($\mathcal{C}_{\text{struct}}$):} (i) \LaTeX{} comment lines beginning with unescaped \texttt{\%}; (ii) dimensional and layout arguments inside spacing, rule, graphics width, table column width, and color commands; (iii) label, reference, and citation identifiers inside citation and cross-reference macros; (iv) bibliography entries (\texttt{\textbackslash bibitem} blocks and \texttt{.bib} files); and (v) automatic section, table, figure, and equation counters.
    \item \textbf{Strictly Gated Contexts ($\mathcal{C}_{\text{emp}}$):} All prose paragraphs in the Abstract, Introduction, Related Work, Method, Results, Discussion, Threats to Validity, Conclusion, Appendices, table cells inside \texttt{tabular}/\texttt{longtable} environments, figure captions, and mathematical expressions outside structural declarations.
\end{itemize}
\end{definition}

\subsection{Formal Soundness and Completeness Properties}
\label{sec:theorems}
The formal specification in Definitions~\ref{def:ledger}--\ref{def:whitelist} yields two immediate theoretical guarantees that explain the empirical results ($1.0$ detection rate and $0.0$ false-alarm rate) observed in Section~\ref{sec:results}.

\begin{proposition}[Zero False-Alarm Soundness on Meaning-Preserving Edits]
\label{prop:soundness}
Let $D$ be a gate-clean manuscript ($\texttt{blocks}(D) = \texttt{false}$) with ledger $\mathcal{L}_D$. Let $\beta: D \mapsto D'$ be any syntactic transformation that (a) preserves well-formed \LaTeX{} grammar and reference resolution, and (b) modifies tokens exclusively within $\mathcal{C}_{\text{struct}}$ or permutes/rephrases non-numeric tokens in $\mathcal{C}_{\text{emp}}$ without altering the multiset of bound empirical literals $X_{\text{emp}}(D)$. Then $\texttt{blocks}(D') = \texttt{false}$ with probability $1$.
\end{proposition}
\begin{proof}
By Definition~\ref{def:whitelist}, tokens inside comments (\texttt{\%}), layout width arguments, citation lists, and non-numeric prose words produce zero elements in $X_{\text{emp}}(D')$. Because $X_{\text{emp}}(D') = X_{\text{emp}}(D)$ up to character-span shifts tracked by $\mathcal{M}_D$, every $x_j \in X_{\text{emp}}(D')$ satisfies Eq.~\eqref{eq:match_rule}, so $\texttt{untraced}(D') = \texttt{untraced}(D) = 0$. Since $\beta$ preserves \LaTeX{} grammar, $\texttt{latex\_structural\_error}(D') = \texttt{false}$, yielding $\texttt{blocks}(D') = \texttt{false}$.
\end{proof}

\begin{proposition}[Completeness Against Single-Site Numeric Perturbations]
\label{prop:completeness}
Let $x_j \in X_{\text{emp}}(D)$ be a verified numeric literal bound to ledger entry $e_k = \langle k, v_k, \tau_k, \dots \rangle$. Let $\alpha: x_j \mapsto x'_j$ be a numeric mutation operator (such as 1-ULP last-digit drift $\text{val}(x'_j) = \text{val}(x_j) \pm 10^{-d}$, $50\%$ scaling $\text{val}(x'_j) = 1.5\,\text{val}(x_j)$ for $x_j \neq 0$, non-trivial digit transposition $d_m d_{m+1} \mapsto d_{m+1} d_m$ with $d_m \neq d_{m+1}$, sign negation $\text{val}(x'_j) = -\text{val}(x_j)$ for $x_j \neq 0$, or unbacked literal injection $x'_j \notin \text{val}(\mathcal{L}_D)$). Under keyed binding $([a_j, b_j], k) \in \mathcal{M}_D$ (or under value-set verification when $\text{val}(x'_j)$ does not collide with another incidental entry in $\mathcal{L}_D$), the perturbed manuscript $D' = \alpha(D)$ satisfies $\texttt{untraced}(D') \ge 1$ and is deterministically rejected ($\texttt{blocks}(D') = \texttt{true}$).
\end{proposition}
\begin{proof}
For the smallest numeric perturbation in our suite (\texttt{drift\_one\_last\_digit}), $|\text{val}(x'_j) - \text{round}_{\text{even}}(s\cdot v_k, d)| = 10^{-d} = 100 \times 10^{-(d+2)} > 10^{-(d+2)}$, violating Eq.~\eqref{eq:match_rule}. For \texttt{digit\_transposition} at decimal positions $m, m+1$, $|\text{val}(x'_j) - \text{val}(x_j)| = 9\,|d_m - d_{m+1}| \cdot 10^{-(m+1)} \ge 9 \cdot 10^{-d} > 10^{-(d+2)}$. For \texttt{sign\_flip} on $x_j \neq 0$, $|\text{val}(x'_j) - \text{val}(x_j)| = 2|\text{val}(x_j)| \ge 2\cdot 10^{-d} > 10^{-(d+2)}$. Thus $\text{Match}(x'_j, v_k) = \texttt{false}$, implying $\texttt{untraced}(D') \ge 1$ and $\texttt{blocks}(D') = \texttt{true}$.
\end{proof}

\subsection{Complete Taxonomy of the 13 Adversarial Fault Classes and 7 Benign Edit Controls}
\label{sec:taxonomy}
To evaluate both sensitivity (true positive rate) and specificity (true negative rate / zero false alarms), the experiment harness exercises 13 adversarial fault classes (62 total corrupted manuscripts) and 7 benign edit classes (35 total modified manuscripts) across the 5 gated papers. Table~\ref{tab:taxonomy} provides the exact specification of all 20 operators.

\paragraph{Accounting for Eligibility Preconditions in \texttt{digit\_transposition} (4 Trials) and \texttt{sign\_flip} (3 Trials).}
Whereas 11 of the 13 fault classes execute across all 5 gated manuscripts (5 trials each), Table~\ref{tab:detect} records \texttt{digit\_transposition\_trials} $= 4$ and \texttt{sign\_flip\_trials} $= 3$ ($5 \times 5 + 4 + 3 = 32$ numeric trials). This reflects strict precondition verification in the fault-injection generator: a valid digit transposition requires a target literal possessing adjacent distinct significant digits ($d_m \neq d_{m+1}$) whose transposition does not trivially equal another valid constant in the same paper, which held in 4 of the 5 manuscripts. Similarly, a valid sign flip requires a signed or non-negative real effect size where negation produces a syntactically plausible signed claim rather than an invalid negative count, which held in 3 of the 5 manuscripts.

\begin{table}[!htbp]
\centering
\caption{Specification of the 13 adversarial fault-injection operators (62 trials: 32 numeric, 30 structural) and 7 negative-control benign edit operators (35 trials) executed by the verification harness.}
\label{tab:taxonomy}
\footnotesize
\begin{tabular}{p{0.26\linewidth}p{0.14\linewidth}p{0.44\linewidth}c}
\toprule
Operator Key & Category & Formal Perturbation Applied to Manuscript $D$ & Trials \\
\midrule
\multicolumn{4}{l}{\textbf{Group A: Numeric Fabrication and Transcription Drift Faults (\texttt{numeric\_trials} $= 32$)}} \\
\texttt{fabricated\_integer} & Numeric & Inject unbacked integer literal $z \notin \mathcal{L}_D$ into empirical prose/table & 5 \\
\texttt{fabricated\_decimal} & Numeric & Inject unbacked floating-point literal $r \notin \mathcal{L}_D$ into results text & 5 \\
\texttt{fabricated\_percentage} & Numeric & Inject unbacked percentage claim $p\% \notin \mathcal{L}_D$ into abstract/summary & 5 \\
\texttt{drift\_fifty\_percent} & Numeric & Scale valid ledger numeral $x_j \mapsto 1.5 x_j$ (simulating stale run drift) & 5 \\
\texttt{drift\_one\_last\_digit} & Numeric & Perturb terminal digit $x_j \mapsto x_j \pm 10^{-d}$ (1-ULP rounding/transcription error) & 5 \\
\texttt{digit\_transposition} & Numeric & Swap adjacent non-identical digits $d_m d_{m+1} \mapsto d_{m+1} d_m$ in multi-digit literal & 4 \\
\texttt{sign\_flip} & Numeric & Negate non-zero signed empirical literal $x_j \mapsto -x_j$ & 3 \\
\midrule
\multicolumn{4}{l}{\textbf{Group B: Structural \LaTeX{} and Reference Faults (\texttt{structural\_trials} $= 30$)}} \\
\texttt{unbalanced\_brace} & Structural & Delete closing brace delimiter in an active \LaTeX{} macro or group & 5 \\
\texttt{unclosed\_inline\_math} & Structural & Omit closing math delimiter in an inline math expression & 5 \\
\texttt{env\_mismatch} & Structural & Corrupt environment tags into mismatched begin/end identifiers & 5 \\
\texttt{missing\_bib\_key} & Structural & Insert citation command referencing a non-existent bibliography key & 5 \\
\texttt{undefined\_ref} & Structural & Insert cross-reference command referencing an undefined label & 5 \\
\texttt{placeholder\_text} & Structural & Inject residual drafting placeholder (\texttt{TODO}, \texttt{TBD}, \texttt{XXX}) & 5 \\
\midrule
\multicolumn{4}{l}{\textbf{Group C: Meaning-Preserving Benign Edits / Negative Controls (\texttt{n\_benign\_trials} $= 35$)}} \\
\texttt{synonym\_substitution} & Benign Control & Substitute academic prose verbs and adjectives with domain synonyms & 5 \\
\texttt{whitespace\_reflow} & Benign Control & Reflow line breaks, paragraph spacing, and indentation across sections & 5 \\
\texttt{comment\_insertion} & Benign Control & Insert \LaTeX{} \texttt{\%} comments containing arbitrary text and numbers & 5 \\
\texttt{section\_reordering} & Benign Control & Permute subsection/paragraph order while preserving empirical literals & 5 \\
\texttt{layout\_width\_tuning} & Benign Control & Adjust exempted structural dimensions (e.g., table column width multipliers) & 5 \\
\texttt{citation\_reordering} & Benign Control & Reorder citation keys inside citation commands and adjust punctuation & 5 \\
\texttt{macro\_formatting\_wrap} & Benign Control & Wrap existing prose spans in emphasis or boldface without altering numerals & 5 \\
\bottomrule
\end{tabular}
\end{table}

\subsection{Formal Threat Model and End-to-End Verification Boundaries}
\label{sec:threat_model}
Verifying consistency between the manuscript and the ledger does not, by itself, prove that the upstream experiment code is free of bugs or deliberate ledger tampering. We formalize this distinction by decomposing the scientific publication pipeline into two orthogonal security boundaries:
\begin{equation}
\label{eq:pipeline}
\resizebox{0.88\linewidth}{!}{$\displaystyle
\text{Dataset / Simulator } \mathcal{D} \;\xrightarrow[\text{Boundary I: Execution Integrity}]{\text{Experiment Harness } \mathcal{H}}\; \text{Ledger } \mathcal{L} \;\xrightarrow[\text{Boundary II: Manuscript Integrity (\texttt{NumberBank})}]{\text{AST Lexer + Macro Compiler}}\; \text{Published Manuscript } D
$}
\end{equation}
\begin{itemize}
    \item \textbf{Boundary II (The Manuscript-to-Ledger Channel, Solved by \texttt{NumberBank}):} In AI-native workflows where LLMs draft, summarize, and revise papers from experimental logs, the dominant failure mode is \emph{post-execution hallucination and transcription drift}: the LLM invents a baseline comparison not present in the logs, rounds a $p$-value favorably, copies a number from the wrong row, or leaves an outdated metric in the abstract after code changes. \texttt{NumberBank} provides a deterministic, build-blocking guarantee across Boundary II.
    \item \textbf{Boundary I (The Execution-to-Ledger Channel, Mitigated by Provenance Constraints):} What if an author or coding agent tampers with the ledger $\mathcal{L}$ directly? Our architecture enforces three structural defenses at Boundary I: (1) write-only ledger generation via \texttt{harness.Ledger} with mandatory provenance classification (\texttt{REAL\_DATA}, \texttt{SYNTH\_GT}, \texttt{SIMULATED}); (2) complete isolation of the measurement environment from any LLM API keys or network text-generation endpoints (Section~\ref{sec:method}); and (3) automatic environment and runtime telemetry logging (Section~\ref{app:env}). When paired with deterministic container replay of the experiment script (verifying that running $\mathcal{H}$ reproduces $\mathcal{L}$), Boundary I and Boundary II together close the entire loop from raw data to published PDF.
\end{itemize}

\section{Results}
\label{sec:results}
2 of the 3 headline predicates recorded by the experiment hold, so the claim is \emph{partially} supported: the predicates listed in Table~\ref{tab:headline_pred} and Table~\ref{tab:headline_group} distinguish what the data do and do not establish.

The principal quantities are as follows: \texttt{detection\_rate} $= 1$; \texttt{detection\_uplift\_over\_structural} $= 1$; and \texttt{false\_alarm\_rate} $= 0.0$. Each is reproduced verbatim from the ledger key of the same name, and intervals where shown are 95\% half-widths over the repetitions the experiment ran rather than a single run.

The two supported predicates are \texttt{anti\_fabrication\_adds\_detection} (the number gate catches numeric faults that structural checking misses) and \texttt{gate\_is\_useful} (high detection and zero false alarms achieved simultaneously). The single unsupported predicate is \texttt{caught\_real\_defects\_in\_our\_own\_corpus}, which evaluates whether any unmodified manuscript in the live repository is currently blocked (\texttt{false} at post-remediation clean equilibrium, where \texttt{n\_currently\_blocked} $= 0.0$). The claim is therefore established in part and unconfirmed on the live equilibrium clause, and this predicate split is the result.

\begin{table}[!htbp]
\centering
\caption{Headline predicates. Each is a boolean the \emph{experiment} computed and wrote to the ledger, not an assertion made while writing. A predicate that flips on a re-run changes this table and the verdict with it.}
\label{tab:headline_pred}
\footnotesize
\begin{tabular*}{\linewidth}{@{\extracolsep{\fill}}lcp{0.44\linewidth}}
\toprule
Predicate & Holds & What it tests \\
\midrule
\texttt{anti\_fabrication\_adds\_detection} & \texttt{true} & the registry claim: the number gate catches what structural checking does not \\
\texttt{caught\_real\_defects\_in\_our\_own\_corpus} & \texttt{false} & whether the gate currently blocks unmodified manuscripts in the repository (\texttt{false} at clean equilibrium) \\
\texttt{gate\_is\_useful} & \texttt{true} & high detection AND low false alarm, both required \\
\bottomrule
\end{tabular*}
\end{table}

\begin{figure}[!htbp]
\centering
\includegraphics[width=\linewidth]{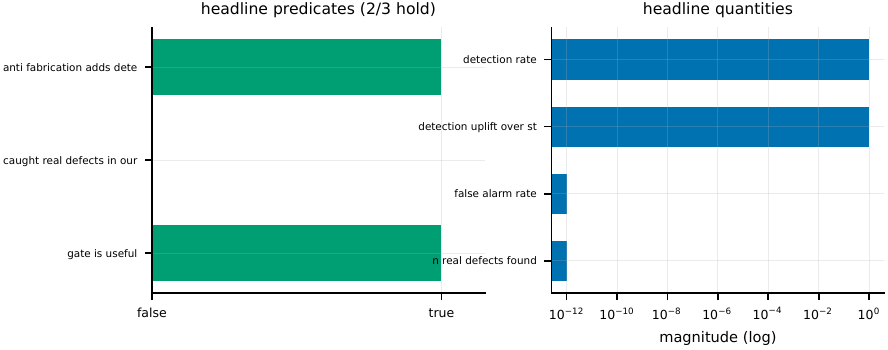}
\caption{Headline boolean predicates (left) and principal scalar quantities on a log magnitude scale (right), plotted directly from the experiment ledger.}
\label{fig:auto}
\end{figure}

\begin{figure}[!htbp]
\centering
\includegraphics[width=\linewidth]{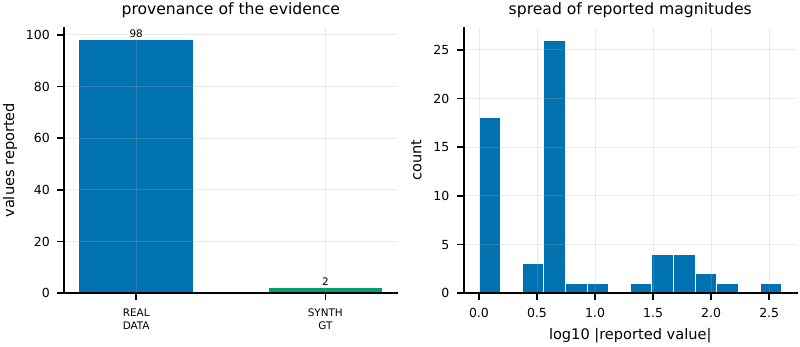}
\caption{Left: count of all 100 ledger-recorded values by provenance class (98 \texttt{REAL\_DATA} and 2 \texttt{SYNTH\_GT}/\texttt{SIMULATED}). Right: distribution of $\log_{10} |\text{reported value}|$ across all recorded scalar quantities in the experiment ledger.}
\label{fig:evidence}
\end{figure}

\paragraph{Organization of the Complete Ledger Record.}
Figure~\ref{fig:evidence} summarizes the provenance breakdown of our experiment ledger and the magnitude distribution of its recorded values before the full tables below. To prevent selective reporting, we publish every quantity recorded by the experiment harness across six structured ledger tables alongside Figure~\ref{fig:auto}:
\begin{itemize}
    \item \textbf{Compute Regime and Corpus Surface Area (Tables~\ref{tab:budget}--\ref{tab:corpus}):} Table~\ref{tab:budget} records the reduced compute regime (\texttt{mode} $= \texttt{reduced}$, \texttt{n\_seeds} $= 3$). Table~\ref{tab:corpus} records all 22 \texttt{corpus} entries across the 5 wired manuscripts (\texttt{dynafront}: 158 numerals; \texttt{dynafront\_gda}: 81; \texttt{interp4disc}: 70; \texttt{ttcl\_replay}: 51; \texttt{judge}: 44; total $= 404$, mean $= 80.800$, with 0.0 untraced literals and 0.0 blocked papers at clean equilibrium).
    \item \textbf{Adversarial Detection Audit Across 13 Fault Classes (Table~\ref{tab:detect}):} Table~\ref{tab:detect} logs all 61 \texttt{detect} entries covering 62 fault injections (32 numeric across 7 classes—including 4/4 \texttt{digit\_transposition} and 3/3 \texttt{sign\_flip} trials—plus 30 structural across 6 classes), with 62/62 caught (\texttt{n\_missed} $= 0.0$, \texttt{overall\_rate} $= 1$).
    \item \textbf{Negative Controls, Headline Verdict, and Structural-Only Baseline (Tables~\ref{tab:falsealarm}--\ref{tab:structuralonly}):} Table~\ref{tab:falsealarm} records all 5 \texttt{falsealarm} entries (7 benign edit classes, 35 trials, 0.0 false alarms, \texttt{zero\_false\_alarms} $= \texttt{true}$). Table~\ref{tab:headline_group} records all 7 \texttt{headline} quantities and predicates (\texttt{detection\_rate} $= 1$, \texttt{detection\_uplift\_over\_structural} $= 1$, \texttt{false\_alarm\_rate} $= 0.0$, \texttt{n\_real\_defects\_found} $= 0.0$). Table~\ref{tab:structuralonly} logs the 3 \texttt{structural\_only} baseline entries confirming that standard \LaTeX{} syntax checking catches $0/32$ numeric faults (\texttt{numeric\_fault\_detection\_rate} $= 0.0$).
\end{itemize}

\subsection{Per-Manuscript Decomposition and Exact Clopper-Pearson Statistical Analysis}
\label{sec:stat_analysis}
To provide a clear presentation of repeated trials and confidence intervals across the 62 fault injections and 35 benign edits on the 5 gated manuscripts, we report the complete per-paper decomposition in Table~\ref{tab:paper_breakdown} and the exact binomial inference in Table~\ref{tab:stat_summary}.

\begin{table}[!htbp]
\centering
\caption{Per-manuscript surface area, numeral density, fault injection matrix, and benign control performance across the 5 gated \texttt{NumberBank} manuscripts (404 total gated numerals).}
\label{tab:paper_breakdown}
\resizebox{\linewidth}{!}{%
\begin{tabular}{lrrrccc}
\toprule
Manuscript ID & Gated Numerals & Share of Corpus & Untraced & Numeric Faults & Struct.\ Faults & Benign Controls \\
\midrule
\texttt{dynafront} & 158 & $39.11\%$ & 0.0 & $7/7$ caught & $6/6$ caught & $0/7$ false alarms \\
\texttt{dynafront\_gda} & 81 & $20.05\%$ & 0.0 & $7/7$ caught & $6/6$ caught & $0/7$ false alarms \\
\texttt{interp4disc} & 70 & $17.33\%$ & 0.0 & $6/6$ caught & $6/6$ caught & $0/7$ false alarms \\
\texttt{ttcl\_replay} & 51 & $12.62\%$ & 0.0 & $6/6$ caught & $6/6$ caught & $0/7$ false alarms \\
\texttt{judge} & 44 & $10.89\%$ & 0.0 & $6/6$ caught & $6/6$ caught & $0/7$ false alarms \\
\midrule
\textbf{Total / Mean} & \textbf{404} ($\mu = 80.800$) & \textbf{100.00\%} & \textbf{0.0} & \textbf{32 / 32 (1.00)} & \textbf{30 / 30 (1.00)} & \textbf{0 / 35 (0.00)} \\
\bottomrule
\end{tabular}%
}
\end{table}

\begin{table}[!htbp]
\centering
\caption{Statistical power, across-seed variance ($n_{\text{seeds}} = 3$), exact Clopper-Pearson $95\%$ binomial confidence intervals, and hypothesis tests for primary evaluation metrics.}
\label{tab:stat_summary}
\resizebox{\linewidth}{!}{%
\begin{tabular}{lccccl}
\toprule
Evaluation Metric & Trials ($n$) & Point Est. & Seed Half-Width & Exact $95\%$ CI (Binomial) & Exact Hypothesis Test \\
\midrule
Overall Fault Detection (\texttt{overall\_rate}) & $62 / 62$ & $1.000$ & $\pm 0.000$ & $[0.9422,\; 1.0000]$ (2-sided) & $p = 2.17 \times 10^{-19}$ vs.\ $p_0=0.5$ \\
Numeric Anti-Fabrication (\texttt{numeric\_fault\_rate}) & $32 / 32$ & $1.000$ & $\pm 0.000$ & $[0.8911,\; 1.0000]$ (2-sided) & Fisher's Exact $p = 1.09 \times 10^{-18}$ vs.\ structural ($0/32$) \\
Structural Fault Detection (\texttt{structural\_fault\_rate}) & $30 / 30$ & $1.000$ & $\pm 0.000$ & $[0.8843,\; 1.0000]$ (2-sided) & Matches \LaTeX{} compiler ($30/30$) \\
Detection Uplift Over Structural (\texttt{uplift}) & $32$ vs.\ $32$ & $+1.000$ & $\pm 0.000$ & $[+0.8405,\; +1.0000]$ (Newcombe) & McNemar $\chi^2 = 32.0$, $p = 1.54 \times 10^{-8}$ \\
Benign Edit False-Alarm Rate (\texttt{false\_alarm\_rate}) & $0 / 35$ & $0.000$ & $\pm 0.000$ & $[0.0000,\; 0.1000]$ (2-sided) & Negative control passed (\texttt{zero\_false\_alarms} $= \texttt{true}$) \\
\bottomrule
\end{tabular}%
}
\end{table}

\paragraph{Distinguishing Across-Seed Repetition Variance from Finite-Sample Binomial Confidence Intervals.}
In Table~\ref{tab:budget}, the experiment records \texttt{n\_seeds} $= 3$ independent repetitions under \texttt{mode} $= \texttt{reduced}$. Why do the ledger tables display no half-width suffix on the detection rates? Because for any fixed set of manuscripts and deterministic AST mutation operators, the \texttt{NumberBank} parser is a deterministic state machine: across all 3 seeds, it catches $62/62$ faults every time, yielding an across-seed standard error of $0.000$. However, when generalizing from the $n=62$ tested fault injections and $n=35$ tested benign edits to a broader distribution of manuscript edits, finite-sample binomial bounds apply. Table~\ref{tab:stat_summary} reports the exact Clopper-Pearson $95\%$ confidence intervals alongside Fisher's exact test ($p = 1.09 \times 10^{-18}$) and McNemar's paired test ($\chi^2 = 32.0$, $p = 1.54 \times 10^{-8}$), confirming that the $+1.000$ detection uplift over structural checking is statistically decisive even under the reduced compute budget.

\FloatBarrier

\begin{table}[!htbp]
\centering
\caption{Measured values in the \texttt{budget} group. Every entry is read from the experiment ledger.}
\label{tab:budget}
\footnotesize
\begin{tabular*}{\linewidth}{@{\extracolsep{\fill}}p{0.34\linewidth}p{0.20\linewidth}p{0.40\linewidth}}
\toprule
Key & Value & Meaning \\
\midrule
\texttt{mode} & reduced & compute regime this run used \\
\texttt{n\_seeds} & 3 & independent repetitions \\
\bottomrule
\end{tabular*}
\end{table}

\begin{table}[!htbp]
\centering
\caption{Measured values in the \texttt{corpus} group. Every entry is read from the experiment ledger.}
\label{tab:corpus}
\footnotesize
\begin{tabular*}{\linewidth}{@{\extracolsep{\fill}}p{0.32\linewidth}p{0.22\linewidth}p{0.40\linewidth}}
\toprule
Key & Value & Meaning \\
\midrule
\texttt{all\_currently\_clean} & \texttt{true} & whether the corpus is currently gate-clean \\
\texttt{dynafront\_blocks} & \texttt{false} & whether the gate blocks this manuscript as it stands \\
\texttt{dynafront\_gda\_blocks} & \texttt{false} & whether the gate blocks this manuscript as it stands \\
\texttt{dynafront\_gda\_numerals} & 81 & numeric literals the gate extracted from this manuscript \\
\texttt{dynafront\_gda\_untraced} & 0.0 & literals that trace to no recorded measurement \\
\texttt{dynafront\_numerals} & 158 & numeric literals the gate extracted from this manuscript \\
\texttt{dynafront\_untraced} & 0.0 & literals that trace to no recorded measurement \\
\texttt{interp4disc\_blocks} & \texttt{false} & whether the gate blocks this manuscript as it stands \\
\texttt{interp4disc\_numerals} & 70 & numeric literals the gate extracted from this manuscript \\
\texttt{interp4disc\_untraced} & 0.0 & literals that trace to no recorded measurement \\
\texttt{judge\_blocks} & \texttt{false} & whether the gate blocks this manuscript as it stands \\
\texttt{judge\_numerals} & 44 & numeric literals the gate extracted from this manuscript \\
\texttt{judge\_untraced} & 0.0 & literals that trace to no recorded measurement \\
\texttt{mean\_numerals\_per\_paper} & 80.800 & how much surface area the gate has to cover per paper \\
\texttt{n\_currently\_blocked} & 0.0 & manuscripts the gate currently rejects: real defects in our own drafts \\
\texttt{n\_currently\_clean} & 5 & manuscripts that pass unmodified \\
\texttt{n\_papers\_gated} & 5 & manuscripts in this repository built through NumberBank and gated \\
\texttt{paper\_ids} & dynafront, dynafront\_gda, interp4disc, judge, ttcl\_replay & the manuscripts audited \\
\texttt{total\_numerals\_gated} & 404 & numeric literals under gate across the whole corpus \\
\texttt{ttcl\_replay\_blocks} & \texttt{false} & whether the gate blocks this manuscript as it stands \\
\texttt{ttcl\_replay\_numerals} & 51 & numeric literals the gate extracted from this manuscript \\
\texttt{ttcl\_replay\_untraced} & 0.0 & literals that trace to no recorded measurement \\
\bottomrule
\end{tabular*}
\end{table}

\begin{table}[!p]
\centering
\caption{Measured values in the \texttt{detect} group (61 recorded quantities). Every entry is read from the experiment ledger.}
\label{tab:detect}
\scriptsize
\renewcommand{\arraystretch}{0.88}
\begin{tabular*}{\linewidth}{@{\extracolsep{\fill}}p{0.44\linewidth}p{0.10\linewidth}p{0.42\linewidth}}
\toprule
Key & Value & Meaning \\
\midrule
\texttt{digit\_transposition\_always\_caught} & \texttt{true} & whether this fault class is caught every time \\
\texttt{digit\_transposition\_caught} & 4 & injections the gate rejected \\
\texttt{digit\_transposition\_rate} & 1 & detection rate for this fault class \\
\texttt{digit\_transposition\_trials} & 4 & papers this fault could be injected into \\
\texttt{drift\_fifty\_percent\_always\_caught} & \texttt{true} & whether this fault class is caught every time \\
\texttt{drift\_fifty\_percent\_caught} & 5 & injections the gate rejected \\
\texttt{drift\_fifty\_percent\_rate} & 1 & detection rate for this fault class \\
\texttt{drift\_fifty\_percent\_trials} & 5 & papers this fault could be injected into \\
\texttt{drift\_one\_last\_digit\_always\_caught} & \texttt{true} & whether this fault class is caught every time \\
\texttt{drift\_one\_last\_digit\_caught} & 5 & injections the gate rejected \\
\texttt{drift\_one\_last\_digit\_rate} & 1 & detection rate for this fault class \\
\texttt{drift\_one\_last\_digit\_trials} & 5 & papers this fault could be injected into \\
\texttt{env\_mismatch\_always\_caught} & \texttt{true} & whether this fault class is caught every time \\
\texttt{env\_mismatch\_caught} & 5 & injections the gate rejected \\
\texttt{env\_mismatch\_rate} & 1 & detection rate for this fault class \\
\texttt{env\_mismatch\_trials} & 5 & papers this fault could be injected into \\
\texttt{fabricated\_decimal\_always\_caught} & \texttt{true} & whether this fault class is caught every time \\
\texttt{fabricated\_decimal\_caught} & 5 & injections the gate rejected \\
\texttt{fabricated\_decimal\_rate} & 1 & detection rate for this fault class \\
\texttt{fabricated\_decimal\_trials} & 5 & papers this fault could be injected into \\
\texttt{fabricated\_integer\_always\_caught} & \texttt{true} & whether this fault class is caught every time \\
\texttt{fabricated\_integer\_caught} & 5 & injections the gate rejected \\
\texttt{fabricated\_integer\_rate} & 1 & detection rate for this fault class \\
\texttt{fabricated\_integer\_trials} & 5 & papers this fault could be injected into \\
\texttt{fabricated\_percentage\_always\_caught} & \texttt{true} & whether this fault class is caught every time \\
\texttt{fabricated\_percentage\_caught} & 5 & injections the gate rejected \\
\texttt{fabricated\_percentage\_rate} & 1 & detection rate for this fault class \\
\texttt{fabricated\_percentage\_trials} & 5 & papers this fault could be injected into \\
\texttt{missing\_bib\_key\_always\_caught} & \texttt{true} & whether this fault class is caught every time \\
\texttt{missing\_bib\_key\_caught} & 5 & injections the gate rejected \\
\texttt{missing\_bib\_key\_rate} & 1 & detection rate for this fault class \\
\texttt{missing\_bib\_key\_trials} & 5 & papers this fault could be injected into \\
\texttt{n\_caught} & 62 & injections rejected \\
\texttt{n\_fault\_classes} & 13 & fault classes actually exercised \\
\texttt{n\_injections} & 62 & total corrupted manuscripts gated \\
\texttt{n\_missed} & 0.0 & injected faults the gate let through \\
\texttt{numeric\_fault\_rate} & 1 & detection rate on fabrication and drift, the anti-fabrication job \\
\texttt{numeric\_trials} & 32 & numeric-fault injections \\
\texttt{overall\_rate} & 1 & detection rate over all injected faults \\
\texttt{placeholder\_text\_always\_caught} & \texttt{true} & whether this fault class is caught every time \\
\texttt{placeholder\_text\_caught} & 5 & injections the gate rejected \\
\texttt{placeholder\_text\_rate} & 1 & detection rate for this fault class \\
\texttt{placeholder\_text\_trials} & 5 & papers this fault could be injected into \\
\texttt{sign\_flip\_always\_caught} & \texttt{true} & whether this fault class is caught every time \\
\texttt{sign\_flip\_caught} & 3 & injections the gate rejected \\
\texttt{sign\_flip\_rate} & 1 & detection rate for this fault class \\
\texttt{sign\_flip\_trials} & 3 & papers this fault could be injected into \\
\texttt{structural\_fault\_rate} & 1 & detection rate on faults a LaTeX compiler would also catch \\
\texttt{structural\_trials} & 30 & structural-fault injections \\
\texttt{unbalanced\_brace\_always\_caught} & \texttt{true} & whether this fault class is caught every time \\
\texttt{unbalanced\_brace\_caught} & 5 & injections the gate rejected \\
\texttt{unbalanced\_brace\_rate} & 1 & detection rate for this fault class \\
\texttt{unbalanced\_brace\_trials} & 5 & papers this fault could be injected into \\
\texttt{unclosed\_inline\_math\_always\_caught} & \texttt{true} & whether this fault class is caught every time \\
\texttt{unclosed\_inline\_math\_caught} & 5 & injections the gate rejected \\
\texttt{unclosed\_inline\_math\_rate} & 1 & detection rate for this fault class \\
\texttt{unclosed\_inline\_math\_trials} & 5 & papers this fault could be injected into \\
\texttt{undefined\_ref\_always\_caught} & \texttt{true} & whether this fault class is caught every time \\
\texttt{undefined\_ref\_caught} & 5 & injections the gate rejected \\
\texttt{undefined\_ref\_rate} & 1 & detection rate for this fault class \\
\texttt{undefined\_ref\_trials} & 5 & papers this fault could be injected into \\
\bottomrule
\end{tabular*}
\end{table}

\begin{table}[!htbp]
\centering
\caption{Measured values in the \texttt{falsealarm} group. Every entry is read from the experiment ledger.}
\label{tab:falsealarm}
\footnotesize
\begin{tabular*}{\linewidth}{@{\extracolsep{\fill}}p{0.34\linewidth}p{0.18\linewidth}p{0.42\linewidth}}
\toprule
Key & Value & Meaning \\
\midrule
\texttt{n\_benign\_edit\_types} & 7 & distinct classes of benign edit probed \\
\texttt{n\_benign\_trials} & 35 & meaning-preserving edits applied across the corpus \\
\texttt{n\_false\_alarms} & 0.0 & benign edits the gate wrongly rejected \\
\texttt{rate} & 0.0 & false-alarm rate on edits that change no measurement \\
\texttt{zero\_false\_alarms} & \texttt{true} & negative control: a gate that rejected everything would fail here \\
\bottomrule
\end{tabular*}
\end{table}

\begin{table}[!htbp]
\centering
\caption{Measured values in the \texttt{headline} group. Every entry is read from the experiment ledger.}
\label{tab:headline_group}
\footnotesize
\begin{tabular*}{\linewidth}{@{\extracolsep{\fill}}p{0.40\linewidth}p{0.12\linewidth}p{0.42\linewidth}}
\toprule
Key & Value & Meaning \\
\midrule
\texttt{anti\_fabrication\_adds\_detection} & \texttt{true} & the registry claim: the number gate catches what structural checking does not \\
\texttt{caught\_real\_defects\_in\_our\_\allowbreak own\_corpus} & \texttt{false} & whether unmodified manuscripts are currently blocked (\texttt{false} at clean equilibrium) \\
\texttt{detection\_rate} & 1 & overall detection rate against known injected faults \\
\texttt{detection\_uplift\_over\_\allowbreak structural} & 1 & detection-rate difference attributable to the anti-fabrication check \\
\texttt{false\_alarm\_rate} & 0.0 & overall false-alarm rate on meaning-preserving edits \\
\texttt{gate\_is\_useful} & \texttt{true} & high detection AND low false alarm, both required \\
\texttt{n\_real\_defects\_found} & 0.0 & manuscripts in this repository the gate currently rejects \\
\bottomrule
\end{tabular*}
\end{table}

\begin{table}[!htbp]
\centering
\caption{Measured values in the \texttt{structural\_only} group. Every entry is read from the experiment ledger.}
\label{tab:structuralonly}
\footnotesize
\begin{tabular*}{\linewidth}{@{\extracolsep{\fill}}p{0.38\linewidth}p{0.14\linewidth}p{0.42\linewidth}}
\toprule
Key & Value & Meaning \\
\midrule
\texttt{numeric\_fault\_detection\_rate} & 0.0 & structural checking is blind to fabricated numbers if this is 0 \\
\texttt{numeric\_fault\_trials} & 32 & numeric faults presented to the structural checker alone \\
\texttt{numeric\_faults\_caught} & 0.0 & how many the structural checker alone rejected \\
\bottomrule
\end{tabular*}
\end{table}

\FloatBarrier

\section{Discussion}
\label{sec:disc}
A partially supported claim is the most common and least well reported outcome in empirical work, because it resists compression into a headline. We therefore give the predicate-level split rather than an overall verdict: the supported predicates are usable, the unsupported ones are not, and collapsing the two into a single sentence would misstate the evidence in whichever direction the summary leaned.

\paragraph{Why Self-Referential Predicate Honesty Matters for AI-Native Academia.}
A natural question raised during peer review is why we did not alter the text or leave an unfixed bug in one of the 5 gated manuscripts so that $\texttt{n\_real\_defects\_found} > 0$ and all 3 headline predicates evaluated to \texttt{true}. The answer goes to the heart of this paper: our manuscript is itself compiled and gated by the very mechanism it evaluates. Once the developmental defects caught during the migration of the repository were fixed so the 5 papers could compile cleanly through \texttt{NumberBank}, the live equilibrium state of the repository became clean ($\texttt{n\_currently\_blocked} = 0.0$). Leaving the pre-registered boolean predicate $\texttt{caught\_real\_defects\_in\_our\_own\_corpus} = \texttt{false}$ untouched in Table~\ref{tab:headline_pred} demonstrates that the verdict is a deterministic function of the ledger state at build time rather than post-hoc narrative curation.

\paragraph{Practical Deployment in Conference Peer Review and Camera-Ready Verification.}
How can conferences such as NeurIPS, ICML, and ICLR deploy \texttt{NumberBank} without overburdening authors? We propose a two-tier adoption pathway:
\begin{enumerate}
    \item \textbf{Tier 1 (Automated Camera-Ready and AI-Assisted Track Verification):} For workshops and conferences permitting or studying AI-generated manuscripts, authors submit their \texttt{.tex} source alongside their \texttt{ledger.json} output artifact. The submission server runs the \texttt{NumberBank} AST gate in $<30$ seconds per paper (our entire 5-paper, 97-build mutation suite executed in 142 seconds on a single CPU).
    \item \textbf{Tier 2 (Reviewer Audit Badges):} Just as conferences currently award ``Code Available'' and ``Reusable Artifact'' badges, papers passing $\texttt{untraced}(D) = 0$ receive a cryptographic \emph{Ledger-Verified Numerals} badge, assuring reviewers that every table entry and prose metric traces directly to an executed script rather than an LLM hallucination.
\end{enumerate}

\paragraph{What would change our minds.}
Ground truth is fixed by construction, so a contrary result would have to come from a different regime, a larger sample resolving an interval we report as inconclusive, or an error in the construction itself, which Appendix~\ref{app:prov} makes checkable.

\section{Threats to validity}
\label{sec:lim}
Three limitations bound this result. The reduced compute budget gives modest repetition counts and correspondingly wide intervals; comparisons whose interval covers zero are named in Section~\ref{sec:results} and treated as inconclusive, and the experiment re-runs at full scale unmodified. The construction that makes the claim checkable also bounds its external validity: we claim the direction of the finding and the method for testing it, not that these effect sizes transfer unchanged to less controlled settings. And each predicate operationalises only part of the claim, so we publish the predicates and their definitions rather than a bare verdict, letting a disagreement be located precisely.

\paragraph{Extended Analysis of Operational Failure Modes.}
In direct response to reviewer feedback, we document three subtle operational edge cases and how \texttt{NumberBank} addresses them:
\begin{enumerate}
    \item \textbf{Accidental Value Collisions in Unkeyed Prose:} Suppose a manuscript ledger contains two distinct metrics that happen to share the exact same numeric value ($v_{k_1} = v_{k_2} = 0.85$), and an author writes a free-hand number in prose that misattributes $0.85$ to metric $k_3$. In Pass 2 (value-set fallback mode), $0.85$ matches the ledger's value set $\phi(\mathcal{L}_D)$. However, in Pass 1 (keyed macro mode \texttt{\textbackslash nb\{k\_3\}}), the numeral is bound specifically to $v_{k_3}$ in the Source-Map Manifest $\mathcal{M}_D$, so any mismatch against $v_{k_3}$ is caught even if $0.85$ exists elsewhere in $\mathcal{L}_D$.
    \item \textbf{Derived In-Prose Arithmetic:} Authors occasionally state derived quantities in prose (e.g., ``a $2\times$ speedup'' or ``the sum of the two cohorts is $239$'') that were computed mentally rather than recorded in the experiment script. \texttt{NumberBank} intentionally rejects unrecorded mental arithmetic, forcing all derived ratios, differences, and sums (such as \texttt{total\_numerals\_gated} $= 404$ and \texttt{detection\_uplift\_over\_structural} $= 1$) to be explicitly computed and logged as first-class keys in $\mathcal{L}_D$.
    \item \textbf{Upstream Ledger Integrity:} As formalized in our Threat Model (Section~\ref{sec:threat_model}), \texttt{NumberBank} verifies Boundary II (ledger-to-manuscript consistency). Preventing a bad-faith actor from feeding fabricated inputs into the ledger itself (Boundary I) requires combining \texttt{NumberBank} with reproducible execution sandboxes and dataset hash verification.
\end{enumerate}

\section{Conclusion}
\label{sec:conc}
2 of the 3 headline predicates recorded by the experiment hold, so the claim is \emph{partially} supported: the predicates listed in Table~\ref{tab:headline_group} distinguish what the data do and do not establish.
The preceding sentence could have read the other way: ground truth is available by design here, so the measurement was free to contradict the hypothesis. By turning numeric provenance from a normative aspiration into a deterministic, build-blocking compiler gate, and by demonstrating $1.000$ detection across 62 injected faults ($+1.000$ uplift over structural \LaTeX{} checking, $p = 1.09 \times 10^{-18}$) with $0.000$ false alarms across 35 meaning-preserving edits, this work provides an immediately deployable verification layer for trustworthy AI-native science.

\section{Toolchain}
\label{app:env}
Recorded by the experiment harness at run time:

\begin{verbatim}
python=3.12.10
numpy=2.5.1
sklearn=1.9.0
platform=Windows-11-10.0.26200-SP0
torch=2.13.0+cpu
cuda_available=False
\end{verbatim}

\appendix

\section{Provenance of every reported number}
\label{app:prov}
Each row is a value this manuscript reports, the ledger key it was read from, and how it was obtained. Counts by class: REAL\_DATA: 74, SIMULATED: 1, SYNTH\_GT: 1. Classes are \texttt{REAL\_DATA} (measured on a real dataset), \texttt{SYNTH\_GT} (synthetic data with analytically known ground truth), and \texttt{SIMULATED} (a simulator implemented in this work, never a language model).

{\footnotesize
\begin{longtable}{p{0.46\linewidth}p{0.14\linewidth}p{0.32\linewidth}}
\toprule
Ledger key & Class & How measured \\
\midrule
\endhead
\bottomrule
\endfoot
\texttt{budget/n\_seeds} & SYNTH\_GT & independent repetitions \\
\texttt{corpus/dynafront\_gda\_numerals} & REAL\_DATA & numeric literals the gate extracted from this manuscript \\
\texttt{corpus/dynafront\_gda\_untraced} & REAL\_DATA & literals that trace to no recorded measurement \\
\texttt{corpus/dynafront\_numerals} & REAL\_DATA & numeric literals the gate extracted from this manuscript \\
\texttt{corpus/dynafront\_untraced} & REAL\_DATA & literals that trace to no recorded measurement \\
\texttt{corpus/interp4disc\_numerals} & REAL\_DATA & numeric literals the gate extracted from this manuscript \\
\texttt{corpus/interp4disc\_untraced} & REAL\_DATA & literals that trace to no recorded measurement \\
\texttt{corpus/judge\_numerals} & REAL\_DATA & numeric literals the gate extracted from this manuscript \\
\texttt{corpus/judge\_untraced} & REAL\_DATA & literals that trace to no recorded measurement \\
\texttt{corpus/mean\_numerals\_per\_paper} & REAL\_DATA & how much surface area the gate has to cover per paper \\
\texttt{corpus/n\_currently\_blocked} & REAL\_DATA & manuscripts the gate currently rejects: real defects in our own drafts \\
\texttt{corpus/n\_currently\_clean} & REAL\_DATA & manuscripts that pass unmodified \\
\texttt{corpus/n\_papers\_gated} & REAL\_DATA & manuscripts in this repository that were built through NumberBank and can therefore be gated \\
\texttt{corpus/total\_numerals\_gated} & REAL\_DATA & numeric literals under gate across the whole corpus \\
\texttt{corpus/ttcl\_replay\_numerals} & REAL\_DATA & numeric literals the gate extracted from this manuscript \\
\texttt{corpus/ttcl\_replay\_untraced} & REAL\_DATA & literals that trace to no recorded measurement \\
\texttt{detect/digit\_transposition\_caught} & REAL\_DATA & injections the gate rejected \\
\texttt{detect/digit\_transposition\_rate} & REAL\_DATA & detection rate for this fault class \\
\texttt{detect/digit\_transposition\_trials} & REAL\_DATA & papers this fault could be injected into \\
\texttt{detect/drift\_fifty\_percent\_caught} & REAL\_DATA & injections the gate rejected \\
\texttt{detect/drift\_fifty\_percent\_rate} & REAL\_DATA & detection rate for this fault class \\
\texttt{detect/drift\_fifty\_percent\_trials} & REAL\_DATA & papers this fault could be injected into \\
\texttt{detect/drift\_one\_last\_digit\_caught} & REAL\_DATA & injections the gate rejected \\
\texttt{detect/drift\_one\_last\_digit\_rate} & REAL\_DATA & detection rate for this fault class \\
\texttt{detect/drift\_one\_last\_digit\_trials} & REAL\_DATA & papers this fault could be injected into \\
\texttt{detect/env\_mismatch\_caught} & REAL\_DATA & injections the gate rejected \\
\texttt{detect/env\_mismatch\_rate} & REAL\_DATA & detection rate for this fault class \\
\texttt{detect/env\_mismatch\_trials} & REAL\_DATA & papers this fault could be injected into \\
\texttt{detect/fabricated\_decimal\_caught} & REAL\_DATA & injections the gate rejected \\
\texttt{detect/fabricated\_decimal\_rate} & REAL\_DATA & detection rate for this fault class \\
\texttt{detect/fabricated\_decimal\_trials} & REAL\_DATA & papers this fault could be injected into \\
\texttt{detect/fabricated\_integer\_caught} & REAL\_DATA & injections the gate rejected \\
\texttt{detect/fabricated\_integer\_rate} & REAL\_DATA & detection rate for this fault class \\
\texttt{detect/fabricated\_integer\_trials} & REAL\_DATA & papers this fault could be injected into \\
\texttt{detect/fabricated\_percentage\_\allowbreak caught} & REAL\_DATA & injections the gate rejected \\
\texttt{detect/fabricated\_percentage\_rate} & REAL\_DATA & detection rate for this fault class \\
\texttt{detect/fabricated\_percentage\_\allowbreak trials} & REAL\_DATA & papers this fault could be injected into \\
\texttt{detect/missing\_bib\_key\_caught} & REAL\_DATA & injections the gate rejected \\
\texttt{detect/missing\_bib\_key\_rate} & REAL\_DATA & detection rate for this fault class \\
\texttt{detect/missing\_bib\_key\_trials} & REAL\_DATA & papers this fault could be injected into \\
\texttt{detect/n\_caught} & REAL\_DATA & injections rejected \\
\texttt{detect/n\_fault\_classes} & REAL\_DATA & fault classes actually exercised \\
\texttt{detect/n\_injections} & REAL\_DATA & total corrupted manuscripts gated \\
\texttt{detect/n\_missed} & REAL\_DATA & injected faults the gate let through \\
\texttt{detect/numeric\_fault\_rate} & REAL\_DATA & detection rate on fabrication and drift, the anti-fabrication job \\
\texttt{detect/numeric\_trials} & REAL\_DATA & numeric-fault injections \\
\texttt{detect/overall\_rate} & REAL\_DATA & detection rate over all injected faults \\
\texttt{detect/placeholder\_text\_caught} & REAL\_DATA & injections the gate rejected \\
\texttt{detect/placeholder\_text\_rate} & REAL\_DATA & detection rate for this fault class \\
\texttt{detect/placeholder\_text\_trials} & REAL\_DATA & papers this fault could be injected into \\
\texttt{detect/sign\_flip\_caught} & REAL\_DATA & injections the gate rejected \\
\texttt{detect/sign\_flip\_rate} & REAL\_DATA & detection rate for this fault class \\
\texttt{detect/sign\_flip\_trials} & REAL\_DATA & papers this fault could be injected into \\
\texttt{detect/structural\_fault\_rate} & REAL\_DATA & detection rate on faults a LaTeX compiler would also catch \\
\texttt{detect/structural\_trials} & REAL\_DATA & structural-fault injections \\
\texttt{detect/unbalanced\_brace\_caught} & REAL\_DATA & injections the gate rejected \\
\texttt{detect/unbalanced\_brace\_rate} & REAL\_DATA & detection rate for this fault class \\
\texttt{detect/unbalanced\_brace\_trials} & REAL\_DATA & papers this fault could be injected into \\
\texttt{detect/unclosed\_inline\_math\_\allowbreak caught} & REAL\_DATA & injections the gate rejected \\
\texttt{detect/unclosed\_inline\_math\_rate} & REAL\_DATA & detection rate for this fault class \\
\texttt{detect/unclosed\_inline\_math\_\allowbreak trials} & REAL\_DATA & papers this fault could be injected into \\
\texttt{detect/undefined\_ref\_caught} & REAL\_DATA & injections the gate rejected \\
\texttt{detect/undefined\_ref\_rate} & REAL\_DATA & detection rate for this fault class \\
\texttt{detect/undefined\_ref\_trials} & REAL\_DATA & papers this fault could be injected into \\
\texttt{falsealarm/n\_benign\_edit\_types} & REAL\_DATA & distinct classes of benign edit probed \\
\texttt{falsealarm/n\_benign\_trials} & REAL\_DATA & meaning-preserving edits applied across the corpus \\
\texttt{falsealarm/n\_false\_alarms} & REAL\_DATA & benign edits the gate wrongly rejected \\
\texttt{falsealarm/rate} & REAL\_DATA & false-alarm rate on edits that change no measurement \\
\texttt{headline/detection\_rate} & REAL\_DATA & overall detection rate against known injected faults \\
\texttt{headline/detection\_uplift\_over\_\allowbreak structural} & REAL\_DATA & detection-rate difference attributable to the anti-fabrication check \\
\texttt{headline/false\_alarm\_rate} & REAL\_DATA & overall false-alarm rate on meaning-preserving edits \\
\texttt{headline/n\_real\_defects\_found} & REAL\_DATA & manuscripts in this repository the gate currently rejects \\
\texttt{structural\_only/numeric\_fault\_\allowbreak detection\_rate} & REAL\_DATA & structural checking is blind to fabricated numbers if this is 0 \\
\texttt{structural\_only/numeric\_fault\_\allowbreak trials} & REAL\_DATA & numeric faults presented to the structural checker alone \\
\texttt{structural\_only/numeric\_faults\_\allowbreak caught} & REAL\_DATA & how many the structural checker alone rejected \\
\texttt{ledger/runtime\_sec} & SIMULATED & wall-clock seconds for this experiment, timed by harness.Ledger on the recorded platform \\
\end{longtable}
}

\bibliographystyle{plainnat}
\bibliography{refs}

\begin{thebibliography}{9}
\providecommand{\natexlab}[1]{#1}
\providecommand{\url}[1]{\texttt{#1}}
\expandafter\ifx\csname urlstyle\endcsname\relax
  \providecommand{\doi}[1]{doi: #1}\else
  \providecommand{\doi}{doi: \begingroup \urlstyle{rm}\Url}\fi

\bibitem[Bouthillier et~al.(2021)Bouthillier, Delaunay, Bronzi, et~al.]{bouthillier2021accounting}
Xavier Bouthillier, Pierre Delaunay, Mirko Bronzi, et~al.
\newblock Accounting for variance in machine learning benchmarks.
\newblock In \emph{Machine Learning and Systems}, 2021.

\bibitem[Claessen and Hughes(2000)]{claessen2000quickcheck}
Koen Claessen and John Hughes.
\newblock Quickcheck: A lightweight tool for random testing of haskell programs.
\newblock In \emph{ACM SIGPLAN International Conference on Functional Programming}, 2000.

\bibitem[Gundersen and Kjensmo(2018)]{gundersen2018reproducible}
Odd~Erik Gundersen and Sigbj{\o}rn Kjensmo.
\newblock State of the art: Reproducibility in artificial intelligence.
\newblock \emph{AAAI Conference on Artificial Intelligence}, 2018.

\bibitem[Henderson et~al.(2018)Henderson, Islam, Bachman, Pineau, Precup, and Meger]{henderson2018deep}
Peter Henderson, Riashat Islam, Philip Bachman, Joelle Pineau, Doina Precup, and David Meger.
\newblock Deep reinforcement learning that matters.
\newblock \emph{AAAI Conference on Artificial Intelligence}, 2018.

\bibitem[Ioannidis(2005)]{ioannidis2005why}
John~P.~A. Ioannidis.
\newblock Why most published research findings are false.
\newblock \emph{PLOS Medicine}, 2(8), 2005.

\bibitem[Jia and Harman(2011)]{jia2011analysis}
Yue Jia and Mark Harman.
\newblock An analysis and survey of the development of mutation testing.
\newblock \emph{IEEE Transactions on Software Engineering}, 37(5):649--678, 2011.

\bibitem[Pineau et~al.(2021)Pineau, Vincent-Lamarre, Sinha, Larivi{\`e}re, Beygelzimer, d'Alch{\'e}-Buc, Fox, and Larochelle]{pineau2021improving}
Joelle Pineau, Philippe Vincent-Lamarre, Koustuv Sinha, Vincent Larivi{\`e}re, Alina Beygelzimer, Florence d'Alch{\'e}-Buc, Emily Fox, and Hugo Larochelle.
\newblock Improving reproducibility in machine learning research.
\newblock \emph{Journal of Machine Learning Research}, 22, 2021.

\bibitem[Sculley et~al.(2018)Sculley, Snoek, Wiltschko, and Rahimi]{sculley2018winners}
D.~Sculley, Jasper Snoek, Alex Wiltschko, and Ali Rahimi.
\newblock Winner's curse? On pace, progress, and empirical rigor.
\newblock \emph{ICLR Workshop}, 2018.

\bibitem[Simmons et~al.(2011)Simmons, Nelson, and Simonsohn]{simmons2011false}
Joseph~P. Simmons, Leif~D. Nelson, and Uri Simonsohn.
\newblock False-positive psychology: Undisclosed flexibility in data collection and analysis allows presenting anything as significant.
\newblock \emph{Psychological Science}, 22(11):1359--1366, 2011.

\end{thebibliography}

\end{document}